\documentclass[10pt,twocolumn,letterpaper]{article}
\usepackage[pagenumbers]{cvpr}
\usepackage[T1]{fontenc}
\usepackage{times,graphicx,amsmath,amssymb,amsthm,booktabs,multirow}
\usepackage{algorithm,algpseudocode}
\usepackage{microtype}
\usepackage{stfloats,placeins}
\usepackage{capt-of}
\definecolor{cvprblue}{rgb}{0.21,0.49,0.74}
\usepackage[pagebackref,breaklinks,colorlinks,allcolors=cvprblue]{hyperref}
\newcommand{\method}{Mid-JEPA}
\newcommand{\sg}{\operatorname{sg}}
\newcommand{\mse}{\operatorname{mse}}
\newcommand{\plan}{\operatorname{plan}}
\newcommand{\PLAN}{\operatorname{PLAN}}
\newcommand{\R}{\mathbb{R}}

\title{\method{}: Learning Representations and Control\protect\\through Multiscale Goal Decomposition}
\author{%
Jiazhe Hu\textsuperscript{1}\quad Donghai Hong\textsuperscript{1,2}\quad Jingqi Wang\textsuperscript{2}\quad Chenlong Song\textsuperscript{1,2}\\
Yaodong Yang\textsuperscript{1}\quad Juntao Dai\textsuperscript{2}\quad Jiaming Ji\textsuperscript{2}\quad Boyuan Chen\textsuperscript{1,2,}\thanks{Corresponding author. Email: boyuan@physis-ai.com}\\[4pt]
{\normalsize\textsuperscript{1}Peking University}\quad {\normalsize\textsuperscript{2}Physis AI}}
\hypersetup{pdftitle={Mid-JEPA: Learning Representations and Control through Multiscale Goal Decomposition},
  pdfauthor={Jiazhe Hu, Donghai Hong, Jingqi Wang, Chenlong Song, Yaodong Yang, Juntao Dai, Jiaming Ji, Boyuan Chen}}
\begin{document}
\makeatletter
\def\theHALG@line{\thealgorithm.\arabic{ALG@line}}
\makeatother
\setcounter{footnote}{1} 
\maketitle
\begin{abstract}
Visual goal-conditioned control is a fundamental problem in embodied intelligence, bridging visual perception and goal-directed control. Prior work has used planning and goal decomposition to improve control, and dynamics modeling to learn visual representations; we explore whether goal decomposition and dynamics modeling can jointly shape representations for control. We introduce the Midpoint Joint-Embedding Predictive Architecture (Mid-JEPA), a method that jointly learns visual representations and control from offline trajectories through multiscale goal decomposition in latent space. The model recursively decomposes a start-to-goal trajectory by predicting latent representations at temporal midpoints as subgoals, with action prediction across temporal scales providing supervision. We evaluate Mid-JEPA across a range of navigation and robotic manipulation tasks. The learned representations improve average control success rates by 13.1 percentage points, while using learned goal decomposition for coarse-to-fine planning and control at deployment yields an average improvement of 11.7 percentage points. These results highlight the potential of combining representation learning with goal decomposition to learn both control representations and planning capabilities.
\end{abstract}

\section{Introduction}
\label{sec:intro}

\begin{figure*}[t]
\centering
\includegraphics[width=\textwidth]{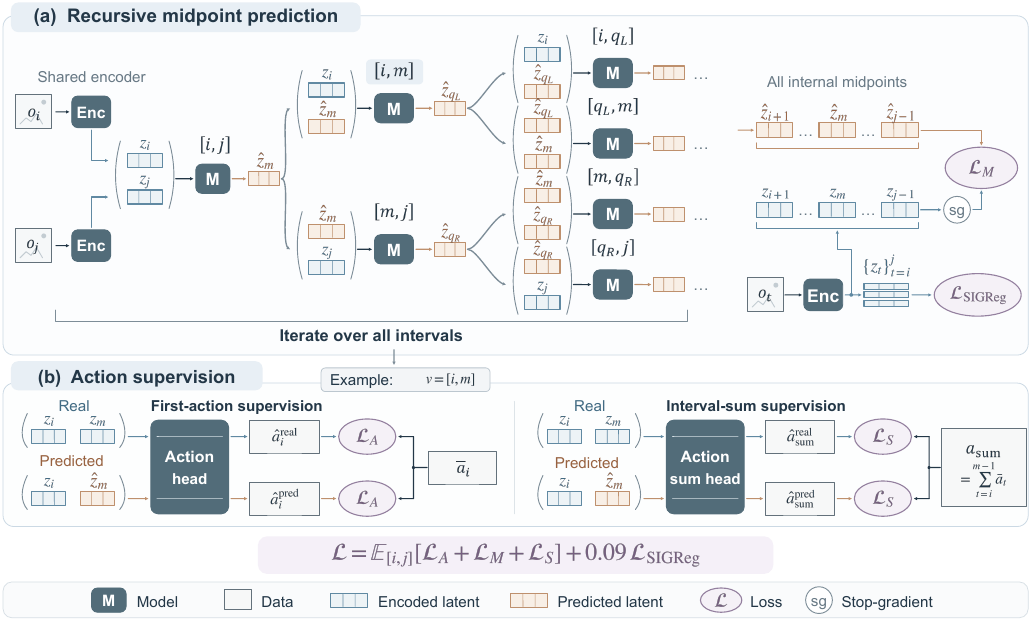}
\caption{\textbf{Complete-tree training of control representations.} (a) A shared encoder maps real observations to embeddings. A shared midpoint predictor recursively fills each interval; predicted endpoints remain differentiable through subsequent calls. Predictions are matched to detached real midpoint embeddings, and SIGReg regularizes sampled real embeddings. (b) The shared native action head $A$ and auxiliary sum head $S$ receive real and recursively predicted endpoint pairs. $A$ predicts the interval's first action; $S$ predicts its standardized action sum. Training continues to one-step leaves.}
\label{fig:method}
\end{figure*}
Visual goal-conditioned control requires an agent to act on its current observation to reach a desired state specified by a goal image~\cite{NEURIPS2018_7ec69dd4, ebert2018visual, pertsch2020gcp, zhou2025dinowm}. In long-horizon navigation and robotic manipulation, the current state and final goal are often connected by a sequence of intermediate states and coordinated actions. For example, picking up an object requires approaching it, establishing contact, and lifting it. Effective control therefore requires visual representations that support action prediction and the
decomposition of distant goals into intermediate steps.

Prior work approaches this problem from several directions. Goal-conditioned policies learn to select actions from the current observation and goal~\cite{eysenbach2022contrastive,nguyen2026latent}. Predictive representation learning and world models learn visual representations and support planning by modeling how states change under actions~\cite{sobal2025pldm,maes2026lewm}. Hierarchical control and goal decomposition introduce intermediate targets to break long-horizon tasks into shorter control problems~\cite{pertsch2020gcp,jurgenson2020sgt,park2023hiql,zhang2026hwm,zhang2026hjepa}. These approaches demonstrate the value of behavioral prediction and goal decomposition for control. We explore whether goal decomposition and multiscale behavioral prediction can be trained jointly, enabling a single model to learn both visual representations for control and a decomposition mechanism for planning.

Our design rests on three related considerations. First, nearer intermediate goals may make the current action easier to predict from visual representations. Second, for a fixed total temporal span and number of subgoals, balancing the intervals avoids leaving some subproblems with disproportionately long control horizons. This motivates splitting intervals at their temporal midpoints. Third, recursive bisection builds the intermediate states progressively. Compared
with sequential generation, it shortens the longest chain of predictor calls when
generating a full trajectory and the corresponding gradient path during training.

We introduce the Midpoint Joint-Embedding Predictive Architecture (Mid-JEPA), which incorporates goal decomposition directly into visual encoder training so that intermediate-state and action prediction jointly shape the latent space. The model encodes the start and end images of an offline trajectory into a shared latent space, predicts the representation at the temporal midpoint, and recursively decomposes the two resulting intervals using the predicted midpoint as an endpoint. Encodings of real intermediate observations supervise representation prediction, while the first action and action sum of each interval provide behavioral supervision across temporal scales. 

The learned model supports two modes of control. The visual encoder can be paired with a goal-conditioned action head to act directly from the current observation and final goal. Alternatively, the midpoint predictor can generate an ordered sequence of latent subgoals through coarse-to-fine refinement, guiding action with real-observation feedback and replanning. Goal decomposition thus serves both as a training task for visual representations and as a way to organize control at deployment.

We evaluate \method{} across four navigation and robotic manipulation environments. With frozen encoders and a common controller training recipe, \method{} achieves the highest success rate in three environments and performs comparably to the strongest baseline in the fourth, improving over the direct action-supervision baseline by an average of 13.1 percentage points. With the model and native action head held fixed, the best subgoal planning strategy for each environment improves success in all four environments, averaging 11.7 percentage points over direct final-goal execution.

Our contributions are as follows:
\begin{itemize}
\item We introduce \method{}, which jointly learns visual representations and control from offline trajectories through multiscale goal decomposition and action supervision.
\item We develop a coarse-to-fine planning and control strategy that achieves higher success rates than final-goal execution by guiding actions through learned latent subgoals.
\item We demonstrate that training with goal decomposition learns representations better suited to control, yielding higher goal-conditioned success rates across navigation and robotic manipulation tasks.
\end{itemize}

\section{Related Work}
\label{sec:related}
\paragraph{Predictive visual representations and world models.}
I-JEPA learns visual representations by predicting the embeddings of masked image regions~\cite{assran2023ijepa}. Earlier latent dynamics approaches learn representations from pixels to support planning or behavior learning~\cite{watter2015e2c,hafner2019planet,hafner2020dreamer}. Predictive coding and contrastive forward modeling further connect latent prediction with learning representations for control~\cite{shu2020pc3,yan2021cfm}. TD-MPC2 learns latent dynamics for reward-driven control~\cite{hansen2024tdmpc2}, while TD-JEPA uses temporal-difference learning to predict long-term latent dynamics across policies~\cite{bagatella2026tdjepa}. For visual control, DINO-WM learns action-conditioned dynamics over frozen pretrained features and plans toward image goals~\cite{zhou2025dinowm}, while PLDM~\cite{sobal2025pldm} and LeWorldModel~\cite{maes2026lewm} jointly learn visual encoders and latent dynamics from offline interaction data. V-JEPA learns video representations through feature prediction~\cite{bardes2024vjepa}, while V-JEPA~2 combines large-scale video pretraining with action-conditioned post-training for robot planning~\cite{assran2025vjepa2}. In action-conditioned world models, predictors use states and actions to predict future states. Our predictor instead conditions on both trajectory endpoints to complete the intermediate states.

\paragraph{Learning representations for control.}
Inverse dynamics provides behavioral supervision for visual representation learning~\cite{agrawal2016poke,pathak2017curiosity}. ICM learns features by predicting actions between observations~\cite{pathak2017curiosity}; ACRO uses multistep inverse prediction to learn control-relevant representations under exogenous visual distractions~\cite{islam2023acro}. Latent prediction and inverse-dynamics supervision have also been studied within JEPA~\cite{sobal2022slow}, and PLDM combines these objectives with representation regularization~\cite{sobal2025pldm}. DynaMo pretrains visual representations through latent forward and inverse dynamics on in-domain demonstrations without ground-truth action labels~\cite{cui2024dynamo}. Other approaches shape control representations through human-video pretraining~\cite{nair2023r3m}, implicit goal-value learning~\cite{ma2023vip}, or bisimulation metrics~\cite{zhang2021dbc}. Universal Planning Networks learn representations through differentiable planning trained with an imitation objective~\cite{srinivas2018upn}. Representation learning can also be decoupled from policy learning~\cite{stooke2021atc}; GC-IDM learns a controller over frozen LeWorldModel features, mapping the current state, goal, and remaining horizon directly to an action without online search~\cite{nguyen2026latent}. We likewise evaluate frozen representations with a separately trained goal
conditioned controller.

\paragraph{Hierarchical goal decomposition and control.}
GCP recursively predicts intermediate observations between initial and goal images for coarse-to-fine visual planning~\cite{pertsch2020gcp}. Sub-Goal Trees constructs recursive intermediate-state predictions through a goal-directed dynamic programming formulation~\cite{jurgenson2020sgt}. Both provide direct precedents for our recursive decomposition. Goal-based hierarchies such as HIRO and HAC learn high-level subgoal policies and low-level controllers~\cite{nachum2018hiro,levy2019hac}. HIQL organizes control through a high-level latent-subgoal policy and a low-level action policy, jointly learning goal representations~\cite{park2023hiql}. Another route selects subgoals through graph search over past observations~\cite{eysenbach2019sorb} or latent-space optimization using goal-conditioned value functions~\cite{nasiriany2019leap}. Hierarchical world models place temporal abstraction in the dynamics: HWM learns multiscale dynamics and latent macro-actions in a shared state representation space~\cite{zhang2026hwm}, whereas H-JEPA learns a separate representation space at each level~\cite{zhang2026hjepa}. Both use high-level predictions as subgoals for lower-level planning. \method{} builds on recursive endpoint completion, using a shared midpoint predictor trained with intermediate-representation alignment and multiscale action supervision. This makes goal decomposition a training constraint on visual representations as well as a mechanism for generating subgoals at deployment.

\section{\method{}}
\label{sec:method}

We introduce \method{}, a method that jointly learns visual representations and action prediction through multiscale goal decomposition. We first formulate the visual goal-conditioned control problem, then describe recursive midpoint training and its use for closed-loop control.

\subsection{Problem Setup}
\label{sec:problem}
Visual goal-conditioned control aims to generate actions that bring an environment to a desired configuration specified by a goal image~\cite{pertsch2020gcp,zhou2025dinowm}. At each time step $t$, the agent selects an action conditioned on its interaction history and the goal:
\begin{equation}
 a_t\sim\pi(\cdot\mid\mathcal H_t,g),\qquad
 \mathcal H_t=(o_0,a_0,\ldots,a_{t-1},o_t),
 \label{eq:goal-policy}
\end{equation}
where $o_t\in\R^{H\times W\times3}$ is an RGB observation, $a_t\in\R^p$ is an action, and $g\in\R^{H\times W\times3}$ is the goal image. We learn from an offline dataset $\mathcal D=\{\tau^{(n)}\}_{n=1}^{N}$ of observation--action trajectories,
\begin{equation}
 \tau^{(n)}=(o_0^{(n)},a_0^{(n)},\ldots,a_{T_n-1}^{(n)},o_{T_n}^{(n)}),
 \label{eq:offline-trajectories}
\end{equation}
whose lengths $T_n$ may vary across the dataset.

\subsection{Model and Training}
\label{sec:tree}
\label{sec:loss}
\paragraph{Model.}
As shown in Fig.~\ref{fig:method}, a visual encoder and projection head map each observation to $z_t=f_\theta(o_t)\in\R^d$. The midpoint predictor takes two endpoint embeddings and outputs
\begin{equation}
 M_\phi(u,v)=\tfrac12(u+v)+b_\phi([u;v]),
 \label{eq:midpoint}
\end{equation}
where $b_\phi$ is a multilayer perceptron and $[u;v]$ denotes concatenation. An action head $A_\psi$ and an auxiliary action-sum head $S_\omega$ each map an endpoint pair to $\R^p$. All three modules receive only endpoint embeddings and share their parameters across temporal scales.

\paragraph{Recursive midpoint prediction.}
We sample an interval $[i,j]$ from an offline trajectory and encode its observations. At the temporal midpoint $m=\lfloor(i+j)/2\rfloor$, we predict $\hat z_m=M_\phi(z_i,z_j)$, then recursively apply $M$ to $(z_i,\hat z_m)$ and $(\hat z_m,z_j)$ until all intervals contain one action. Each predicted midpoint is supervised by $\mse(\hat z_m,\sg(z_m))$, where $\sg$ stops gradients through the real target and $\mse$ denotes mean squared error. Predicted endpoints remain differentiable throughout the tree, allowing midpoint and action losses on finer intervals to shape both the coarser decomposition and the root endpoint representations.

\begin{figure*}[t]
\centering
\includegraphics[width=\textwidth]{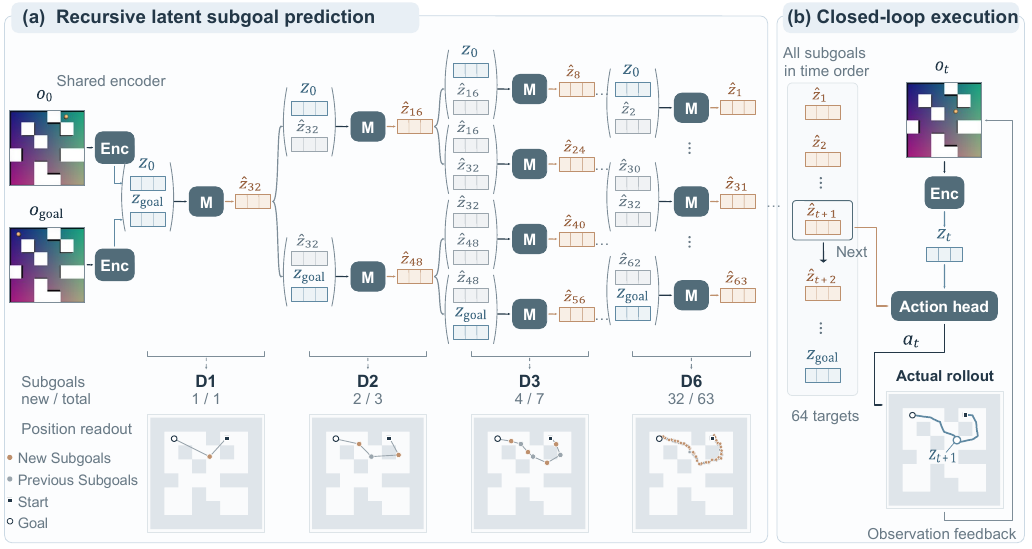}
\caption{\textbf{Recursive latent subgoal prediction and closed-loop execution.} (a) A shared midpoint predictor recursively refines the interval between encoded observation and goal endpoints into ordered latent targets. (b) The action head uses the latest real observation and each target to produce one action. Observation feedback and replanning guide subsequent execution.}
\label{fig:coarse-to-fine}
\label{fig:recursive-execution}
\end{figure*}

\paragraph{Multiscale action supervision.}
Let $\bar a_t$ denote an action standardized using training-set statistics. For an interval $[l,r]$, we train $A$ to predict its first action $\bar a_l$ and $S$ to predict its action sum $a_{\mathrm{sum}}^{l:r}=\sum_{t=l}^{r-1}\bar a_t$. Both heads are supervised on real endpoint pairs $(z_l,z_r)$ and recursively generated pairs $(\hat z_l,\hat z_r)$, as shown in Fig.~\ref{fig:method}(b). At one-step intervals, real-endpoint action prediction corresponds to inverse dynamics~\cite{pathak2017curiosity}; at longer intervals, the same head predicts the first action toward a more distant goal. For an endpoint pair $e=(u,v)$, the losses are
\begin{align}
 \ell_A(e;l,r)&=\mse\!\left(A_\psi(u,v),\bar a_l\right),\nonumber\\
 \ell_S(e;l,r)&=\mse\!\left(\frac{S_\omega(u,v)}{r-l},
                                  \frac{a_{\mathrm{sum}}^{l:r}}{r-l}\right).
 \label{eq:node-action-losses}
\end{align}
These objectives require the endpoint representations to support both immediate action prediction and aggregate action statistics over the interval. The sum head is used only during training.

\paragraph{Joint objective.}
Aggregating action, midpoint, and action-sum losses over the tree gives $\mathcal L_A$, $\mathcal L_M$, and $\mathcal L_S$, respectively. We jointly optimize $f$, $M$, $A$, and $S$ with
\begin{equation}
 \mathcal L=\mathbb E_{[i,j]\sim\mathcal D}
 [\mathcal L_A+\mathcal L_M+\mathcal L_S]
 +0.09\,\mathcal L_{\mathrm{SIGReg}},
 \label{eq:total}
\end{equation}
where SIGReg~\cite{balestriero2025lejepa} regularizes sampled real embeddings to prevent collapse.

\subsection{Coarse-to-Fine Planning and Control}
\label{sec:inference}
Given a current observation $o_t$ and goal image $g$, the learned midpoint predictor decomposes their latent interval into an ordered sequence of targets. An action readout $H_t(u,v)$ then maps the current and target embeddings to an environment action. Figure~\ref{fig:coarse-to-fine} illustrates the decomposition and its execution with observation feedback.

\paragraph{Coarse-to-fine latent planning.}
Starting from $z_t=f_\theta(o_t)$ and $z_g=f_\theta(g)$, one refinement inserts $w=M_\phi(z_t,z_g)$ between the endpoints. Further refinements apply the same predictor to every resulting interval, preserving earlier predictions. After $k$ refinements, the interval is divided into $2^k$ segments. Their ordered right endpoints form the target list
\begin{align}
 Q_0(u,v)&=[v],\nonumber\\
 Q_k(u,v)&=Q_{k-1}(u,w)\mathbin{\Vert}Q_{k-1}(w,v),
 \label{eq:ordered}
\end{align}
where $w=M_\phi(u,v)$ and $\Vert$ concatenates lists. The list excludes the start and contains $2^k-1$ predicted intermediate targets followed by the final goal. Thus $k$ controls the resolution of the latent plan without requiring additional goal images.

\paragraph{Control with observation feedback.}
We denote one execution of this target list by $\plan(k)$ (Algorithm~\ref{alg:execute}). For each target $v$, the controller encodes the latest real observation, computes $a_t=H_t(f_\theta(o_t),v)$, and executes exactly one environment action before advancing to the next target, without waiting for arrival. The list remains fixed within a plan, while the current-observation embedding is refreshed after every action. In particular, $\plan(0)$ takes one action toward the final goal, and $\plan(1)$ takes one action toward a predicted midpoint followed by one toward the final goal.

If the task remains unsolved after a plan, the next plan is generated from the new observation and the same final goal. Execution stops at task success or the action budget.

\begin{algorithm}[t]
\caption{Coarse-to-fine planning and control: $\plan(k)$}
\label{alg:execute}
\small
\begin{algorithmic}[1]
\Require Depth $k$, goal embedding $z_g$, action readout $H_t$
\Require Current observation $o_t$, elapsed actions $t$, budget $B$
\State $q\gets\Call{Targets}{f_\theta(o_t),z_g,k}$
\For{target $v$ in $q$}
  \If{successful or $t\geq B$} \State \Return $(o_t,t)$ \EndIf
  \State $a_t\gets H_t(f_\theta(o_t),v)$
  \State Execute $a_t$; observe $o_{t+1}$; $t\gets t+1$
\EndFor
\State \Return $(o_t,t)$
\Function{Targets}{$u,v,k$}
  \If{$k=0$} \State \Return $[v]$ \EndIf
  \State $w\gets M_\phi(u,v)$
  \State \Return $\Call{Targets}{u,w,k-1}\mathbin{\Vert}\Call{Targets}{w,v,k-1}$
\EndFunction
\end{algorithmic}
\end{algorithm}

\section{Experiments}
\label{sec:experiments}
\subsection{Experimental Setup}
\label{sec:setup}
\begin{figure*}[t]
\centering
\includegraphics[width=0.92\textwidth]{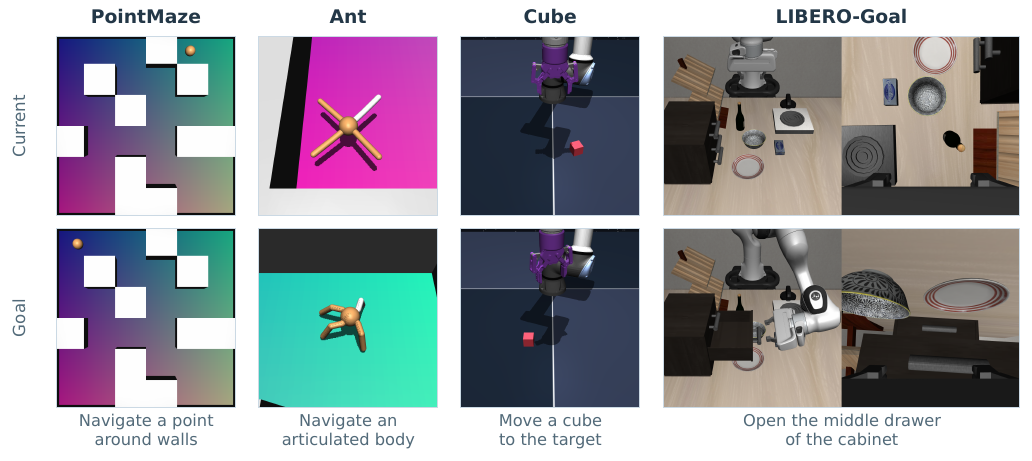}
\caption{\textbf{Visual goal-conditioned tasks.} Current observations (top) and goal observations (bottom) for PointMaze, Ant, Cube, and LIBERO-Goal, re-rendered at higher resolution for display. These environments cover navigation around obstacles, articulated locomotion, object transport, and manipulation of articulated objects.}
\label{fig:tasks}
\end{figure*}
\paragraph{Tasks and data.}
We evaluate \method{} in four environments: PointMaze, AntMaze, Cube, and LIBERO-Goal, as illustrated in Figure~\ref{fig:tasks}. PointMaze requires an agent to navigate around maze obstacles to reach a target position; AntMaze requires a quadruped to coordinate locomotion while navigating a maze; Cube requires a robot arm to pick up a cube and transport it to a target location~\cite{park2025ogbench}. LIBERO-Goal~\cite{liu2023libero} comprises ten manipulation tasks, including object placement, drawer
manipulation, and stove control.

For PointMaze and AntMaze, we use successful trajectories collected with noisy navigation policies. For Cube, we use the expert dataset released by LeWM~\cite{maes2026lewm}. For LIBERO-Goal, we use the official demonstrations and construct evaluation goal images from successful states in the training demonstrations. We use full-task goals in all evaluations.

\paragraph{Baselines.}
\method{} predicts $M(z_0,z_h)$ and recursively bisects the interval. Direct predicts the first action $\hat a_s=A(z_s,z_t)$ over the same set of real trajectory intervals. Sequential starts from $\hat z_0=z_0$ and generates internal representations $\hat z_{t+1}=F(\hat z_t,z_h)$ conditioned on the goal, while learning adjacent actions. These methods share the encoder architecture, data, and update budget. External baselines include LeWM dynamics representations~\cite{maes2026lewm} and publicly pretrained DINOv2 ViT-S/14 features~\cite{oquab2023dinov2}.

\paragraph{Evaluation.}
All methods are evaluated under the same initial conditions and goals, with a budget of 1,000 environment actions and success determined by each environment's native criterion. We report the mean and standard deviation of success rates across three random seeds. Each seed is evaluated on 250 cases in the first three environments and 500 in LIBERO-Goal.

\begin{table*}[tb]
\centering\small
\begin{minipage}{0.82\textwidth}
\caption{\textbf{Goal decomposition with the same native action head.} Success rate (\%, $\uparrow$), mean $\pm$ sample SD over three seeds, with a budget of 1,000 policy actions per evaluation episode. Each schedule repeats until success or the budget is exhausted. Bold marks each column's highest mean.}
\label{tab:inference}
\setlength{\tabcolsep}{6pt}
\begin{tabular*}{\linewidth}{@{\extracolsep{\fill}}lrrrr@{}}
\toprule
Method & PointMaze & Ant & Cube & LIBERO-Goal \\
\midrule
$\plan(0)$ & $66.00{\scriptstyle\,\pm\,4.18}$ & $85.33{\scriptstyle\,\pm\,3.23}$ & $90.93{\scriptstyle\,\pm\,1.01}$ & $18.67{\scriptstyle\,\pm\,2.84}$ \\
$\plan(1)$ & $78.53{\scriptstyle\,\pm\,4.11}$ & $92.53{\scriptstyle\,\pm\,1.85}$ & $96.40{\scriptstyle\,\pm\,1.60}$ & $23.47{\scriptstyle\,\pm\,3.37}$ \\
$\plan(2)$ & $81.20{\scriptstyle\,\pm\,3.67}$ & $93.60{\scriptstyle\,\pm\,0.80}$ & $97.87{\scriptstyle\,\pm\,1.67}$ & $25.47{\scriptstyle\,\pm\,4.51}$ \\
$\plan(3)$ & $82.00{\scriptstyle\,\pm\,3.82}$ & $94.27{\scriptstyle\,\pm\,1.67}$ & $98.27{\scriptstyle\,\pm\,0.23}$ & $\mathbf{27.27}{\scriptstyle\,\pm\,4.04}$ \\
$\plan(4)$ & $82.53{\scriptstyle\,\pm\,4.03}$ & $94.80{\scriptstyle\,\pm\,1.39}$ & $98.27{\scriptstyle\,\pm\,0.61}$ & $26.27{\scriptstyle\,\pm\,4.97}$ \\
$\plan(5)$ & $83.33{\scriptstyle\,\pm\,3.84}$ & $95.07{\scriptstyle\,\pm\,1.62}$ & $99.07{\scriptstyle\,\pm\,0.23}$ & $25.00{\scriptstyle\,\pm\,5.01}$ \\
$\plan(6)$ & $83.60{\scriptstyle\,\pm\,3.20}$ & $95.87{\scriptstyle\,\pm\,2.27}$ & $\mathbf{99.47}{\scriptstyle\,\pm\,0.92}$ & $21.80{\scriptstyle\,\pm\,6.05}$ \\
$\PLAN(6)$ & $\mathbf{84.80}{\scriptstyle\,\pm\,3.02}$ & $\mathbf{96.00}{\scriptstyle\,\pm\,0.69}$ & $99.20{\scriptstyle\,\pm\,0.69}$ & $22.47{\scriptstyle\,\pm\,5.15}$ \\
\bottomrule
\end{tabular*}
\end{minipage}
\end{table*}

\begin{table*}[tb]
\centering\small
\begin{minipage}{0.82\textwidth}
\caption{\textbf{Frozen representations with a common GC readout.} Success rate (\%, $\uparrow$), mean $\pm$ sample SD across three seeds, with a budget of 1,000 policy actions per evaluation episode. Bold marks each column's highest mean.}
\label{tab:representation}
\setlength{\tabcolsep}{6pt}
\begin{tabular*}{\linewidth}{@{\extracolsep{\fill}}lrrrr@{}}
\toprule
Method & PointMaze & Ant & Cube & LIBERO-Goal \\
\midrule
Direct & $59.73{\scriptstyle\,\pm\,5.16}$ & $76.53{\scriptstyle\,\pm\,7.11}$ & $93.60{\scriptstyle\,\pm\,3.56}$ & $32.13{\scriptstyle\,\pm\,2.19}$ \\
Sequential & $66.93{\scriptstyle\,\pm\,5.21}$ & $92.67{\scriptstyle\,\pm\,1.51}$ & $99.07{\scriptstyle\,\pm\,0.61}$ & $31.73{\scriptstyle\,\pm\,1.62}$ \\
LeWM & $\mathbf{82.00}{\scriptstyle\,\pm\,2.43}$ & $0.00{\scriptstyle\,\pm\,0.00}$ & $58.13{\scriptstyle\,\pm\,8.60}$ & $2.87{\scriptstyle\,\pm\,1.29}$ \\
DINOv2-S/14 & $50.93{\scriptstyle\,\pm\,0.61}$ & $66.00{\scriptstyle\,\pm\,2.23}$ & $1.73{\scriptstyle\,\pm\,0.92}$ & $34.87{\scriptstyle\,\pm\,0.95}$ \\
\textbf{\method{}} & $80.93{\scriptstyle\,\pm\,1.85}$ & $\mathbf{94.00}{\scriptstyle\,\pm\,1.44}$ & $\mathbf{99.73}{\scriptstyle\,\pm\,0.46}$ & $\mathbf{39.80}{\scriptstyle\,\pm\,4.23}$ \\
\bottomrule
\end{tabular*}
\end{minipage}
\end{table*}

\label{sec:results}
\subsection{Goal Decomposition for Control}
\label{sec:decomposition-control}
\paragraph{Deployment.}
We fix \method{} and its native action head, repeatedly executing $\plan(k)$ from Section~\ref{sec:inference}: each target receives one action with real-observation feedback, and the target list is regenerated after execution. $\plan(0)$ uses the final goal directly. We compare $k=0,\ldots,6$, since LIBERO's maximum training-tree depth is six.

We also evaluate Repeat $\PLAN(6)$, where $\PLAN(d)$ executes $\plan(d),\ldots,\plan(0)$. This schedule is motivated by the intuition that the remaining trajectory shortens as execution progresses, so decomposition depth decreases at each replan. If the task remains unsolved, another cycle begins.

\paragraph{Results.}
In the first three tasks, mean success is non-decreasing with refinement depth (Table~\ref{tab:inference}). LIBERO-Goal improves and then declines, peaking at depth three. Repeat $\PLAN(6)$ performs strongly on the first three tasks but does not exceed LIBERO-Goal's best fixed depth. These results suggest that finer goal decomposition benefits control over a task-dependent range of depths.

\begin{table*}[tb]
\centering\footnotesize
\caption{\textbf{Physical-state and action readouts.} Test RMSE ($\downarrow$) from frozen visual features, averaged over seeds 4072--4074. We report position, endpoint displacement, and first action in every environment, plus joint or gripper configuration where applicable. Bold marks the lowest mean in each column within each panel.}
\label{tab:probes}
\setlength{\tabcolsep}{1.5pt}
\renewcommand{\arraystretch}{1.08}
\begin{tabular*}{\linewidth}{@{\extracolsep{\fill}}lrrr@{\hspace{7pt}}rrrr@{\hspace{7pt}}rrrr@{\hspace{7pt}}rrrr@{}}
\toprule
 & \multicolumn{3}{c}{PointMaze} & \multicolumn{4}{c}{Ant} & \multicolumn{4}{c}{Cube} & \multicolumn{4}{c}{LIBERO}\\
\cmidrule(lr){2-4}\cmidrule(lr){5-8}\cmidrule(lr){9-12}\cmidrule(lr){13-16}
Method & Pos. & $\Delta$Pos. & \shortstack{First\\action} & Pos. & Joints & $\Delta$Pos. & \shortstack{First\\action} & Pos. & Grip. & $\Delta$Pos. & \shortstack{First\\action} & Pos. & Grip. & $\Delta$Pos. & \shortstack{First\\action} \\
\midrule
\multicolumn{16}{l}{\textit{(a) Linear}}\\[2pt]
Direct & $1.400$ & $1.439$ & $0.860$ & $2.877$ & $0.510$ & $2.361$ & $1.453$ & $2.830$ & $0.061$ & $3.170$ & $0.644$ & $3.920$ & $1.475$ & $3.417$ & $0.708$ \\
Sequential & $0.691$ & $0.768$ & $0.843$ & $0.874$ & $0.445$ & $0.962$ & $1.442$ & $1.798$ & $0.046$ & $1.920$ & $0.636$ & $3.587$ & $0.959$ & $3.003$ & $0.642$ \\
LeWM & $0.524$ & $0.543$ & $\mathbf{0.825}$ & $\mathbf{0.605}$ & $0.825$ & $\mathbf{0.671}$ & $1.804$ & $\mathbf{1.435}$ & $0.058$ & $\mathbf{1.237}$ & $0.871$ & $6.512$ & $2.401$ & $4.981$ & $0.969$ \\
DINOv2 & $0.686$ & $0.885$ & $0.861$ & $1.781$ & $0.624$ & $1.807$ & $1.663$ & $5.625$ & $0.134$ & $5.696$ & $0.806$ & $3.394$ & $1.300$ & $3.347$ & $0.730$ \\
\textbf{\method{}} (ours) & $\mathbf{0.441}$ & $\mathbf{0.525}$ & $0.841$ & $0.794$ & $\mathbf{0.388}$ & $0.922$ & $\mathbf{1.399}$ & $1.466$ & $\mathbf{0.035}$ & $1.598$ & $\mathbf{0.622}$ & $\mathbf{3.154}$ & $\mathbf{0.734}$ & $\mathbf{2.555}$ & $\mathbf{0.587}$ \\
\midrule
\multicolumn{16}{l}{\textit{(b) MLP}}\\[2pt]
Direct & $0.328$ & $0.638$ & $0.589$ & $1.690$ & $0.327$ & $1.456$ & $1.264$ & $1.163$ & $0.034$ & $1.574$ & $0.473$ & $2.724$ & $0.804$ & $2.357$ & $0.555$ \\
Sequential & $0.151$ & $0.294$ & $0.536$ & $0.594$ & $0.292$ & $0.367$ & $1.212$ & $0.779$ & $0.030$ & $1.031$ & $0.442$ & $2.922$ & $0.738$ & $2.310$ & $0.516$ \\
LeWM & $\mathbf{0.056}$ & $\mathbf{0.145}$ & $0.542$ & $\mathbf{0.409}$ & $0.709$ & $\mathbf{0.288}$ & $1.707$ & $\mathbf{0.669}$ & $0.031$ & $0.921$ & $0.707$ & $6.040$ & $2.164$ & $4.476$ & $0.910$ \\
DINOv2 & $0.178$ & $0.295$ & $0.611$ & $1.185$ & $0.391$ & $0.914$ & $1.465$ & $2.942$ & $0.079$ & $3.087$ & $0.701$ & $\mathbf{2.226}$ & $0.831$ & $2.176$ & $0.559$ \\
\textbf{\method{}} (ours) & $0.153$ & $0.250$ & $\mathbf{0.529}$ & $0.647$ & $\mathbf{0.261}$ & $0.403$ & $\mathbf{1.157}$ & $0.723$ & $\mathbf{0.029}$ & $\mathbf{0.875}$ & $\mathbf{0.420}$ & $2.434$ & $\mathbf{0.565}$ & $\mathbf{1.909}$ & $\mathbf{0.472}$ \\
\bottomrule
\end{tabular*}
\par\vspace{3pt}\begin{minipage}{\linewidth}\footnotesize
Pos.: agent position in PointMaze/Ant (native units), object position in Cube/LIBERO (cm). $\Delta$Pos.: endpoint displacement. Grip.: normalized gripper configuration in Cube (unitless), finger-joint opening in LIBERO (cm). Joints/actions use native units.
\end{minipage}
\end{table*}

\begin{table*}[tb]
\centering\small
\caption{\textbf{Architecture ablation.} Success rates with a common goal-conditioned controller (\%, $\uparrow$), mean $\pm$ sample SD across three seeds. All rows use fixed epoch-50 heads and 1,000 policy actions. Bold marks the highest mean per environment and positive gains.}
\label{tab:auxiliary}
\setlength{\tabcolsep}{6pt}
\begin{tabular*}{\textwidth}{@{\extracolsep{\fill}}lrrrrrr@{}}
\toprule
& \multicolumn{3}{c}{Direct} & \multicolumn{3}{c}{\method{}} \\
\cmidrule(lr){2-4}\cmidrule(lr){5-7}
Environment & $-S$ & $+S$ & Gain (pp) & $-S$ & $+S$ & Gain (pp) \\
\midrule
PointMaze & $59.73{\scriptstyle\,\pm\,5.16}$ & $62.53{\scriptstyle\,\pm\,5.43}$ & $\mathbf{+2.80}$ & $77.73{\scriptstyle\,\pm\,2.20}$ & $\mathbf{80.93}{\scriptstyle\,\pm\,1.85}$ & $\mathbf{+3.20}$ \\
Ant & $76.53{\scriptstyle\,\pm\,7.11}$ & $79.73{\scriptstyle\,\pm\,1.01}$ & $\mathbf{+3.20}$ & $92.67{\scriptstyle\,\pm\,2.01}$ & $\mathbf{94.00}{\scriptstyle\,\pm\,1.44}$ & $\mathbf{+1.33}$ \\
Cube & $93.60{\scriptstyle\,\pm\,3.56}$ & $95.87{\scriptstyle\,\pm\,3.03}$ & $\mathbf{+2.27}$ & $\mathbf{99.87}{\scriptstyle\,\pm\,0.23}$ & $99.73{\scriptstyle\,\pm\,0.46}$ & $-0.13$ \\
LIBERO-Goal & $32.13{\scriptstyle\,\pm\,2.19}$ & $38.00{\scriptstyle\,\pm\,2.96}$ & $\mathbf{+5.87}$ & $23.67{\scriptstyle\,\pm\,4.40}$ & $\mathbf{39.80}{\scriptstyle\,\pm\,4.23}$ & $\mathbf{+16.13}$ \\
\bottomrule
\end{tabular*}
\par\vspace{3pt}\begin{minipage}{\textwidth}\footnotesize
Gain is the success-rate increase (pp) from adding $S$: Direct+$S$ vs. Direct and Mid-JEPA vs. Mid-JEPA$-S$, computed before rounding.
\end{minipage}

\par\vspace{8pt}
\centering
\includegraphics[width=\textwidth]{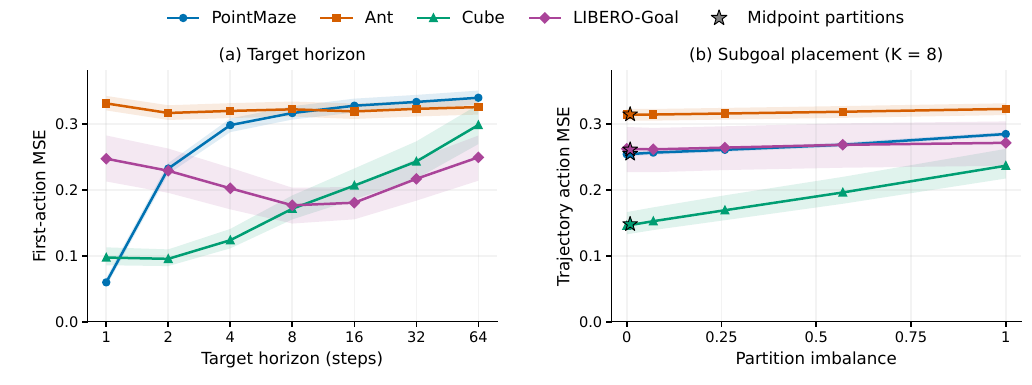}
\captionof{figure}{\textbf{Understanding subgoal decomposition.}
Fixed \method{} encoder and native action head, with real targets over 64-step windows.
(a) First-action error versus target horizon.
(b) Full-window error with eight internal subgoals; 0 is the most uniform partition and 1 the most concentrated.
Curves average over long-interval positions; stars mark midpoint partitions.
Lower standardized MSE is better.
Shading shows pointwise 95\% source-group bootstrap intervals.}
\label{fig:subgoal-insights}
\label{fig:subgoal-horizon}
\label{fig:subgoal-balance}

\end{table*}

\subsection{Evaluating Control Representations}
\label{sec:control-representations}
\paragraph{Control evaluation.}
Following GC-IDM~\cite{nguyen2026latent}, we freeze each encoder and use a common recipe to train a goal-conditioned action head from current and goal representations and a horizon condition, controlling directly toward the final goal.

\method{} achieves the highest mean success on three tasks, approaches the best baseline on PointMaze, and exceeds Direct on all four tasks (Table~\ref{tab:representation}).

\paragraph{Physical and action readout.}
We probe frozen representations for physical states, endpoint changes, and the first action (Table~\ref{tab:probes}). State probes use one embedding; displacement/action probes use both endpoints without horizon input. \method{} yields lower mean errors than Direct on all displayed targets with both readouts. Its advantages over other baselines vary by target: LeWM achieves lower MLP position errors in PointMaze, Ant, and Cube, whereas \method{} achieves the lowest mean MLP errors for Ant joint configurations, gripper configurations in Cube and LIBERO, and first actions in all four environments. On LIBERO, DINOv2 better recovers static object position with an MLP, while \method{} better recovers object displacement. These results support the accessibility of control-relevant configuration and action information in the learned representation.

\subsection{Architecture Ablation}
\label{sec:architecture-ablation}
Conventional one-step inverse dynamics predicts a single action from adjacent observations. Our decomposition produces intervals of different lengths, so we supplement first-action prediction with an interval action-sum head $S$ (Section~\ref{sec:tree}). This supplies supervision over the whole interval while keeping the action output dimension fixed.

Table~\ref{tab:auxiliary} isolates the contribution of $S$ within each architecture using common frozen-encoder GC evaluation. Adding $S$ to Direct improves mean success in all four environments. Adding it to \method{} improves PointMaze, Ant, and LIBERO-Goal by 3.20, 1.33, and 16.13 percentage points, respectively; Cube remains near saturation, with a 0.13-point decrease. These comparisons support interval action supervision, with an environment-dependent benefit.

\subsection{Understanding Subgoal Decomposition}
\label{sec:subgoal-insights}

\paragraph{Do nearer subgoals simplify action prediction?}
We fix the \method{} encoder and native action head $A$. For each held-out trajectory window, we vary the real target $z_r$ over $r\in\{1,2,4,8,16,32,64\}$ while predicting the same first action $a_0$ from $(z_0,z_r)$. Only the target horizon changes; the head is not refitted.

Figure~\ref{fig:subgoal-horizon}(a) shows that intermediate targets simplify action prediction. PointMaze and Cube benefit most from nearby targets, while LIBERO-Goal favors intermediate horizons, with its lowest plotted error at eight steps. Ant is less sensitive to target horizon. These patterns support multiscale decomposition as a way to provide informative targets at different temporal resolutions.

\paragraph{Does balanced placement reduce action error?}
We keep the same encoder and head, fix the number of internal subgoals, and vary their placement within the same 64-step windows. At every step, $A$ predicts the recorded action from the real current state and the next real target. All 64 actions receive equal weight.

Balanced placement provides effective temporal coverage: position-averaged action error increases with concentration in 24 of 28 environment--budget combinations. Midpoint partitions closely track equal spacing across all tested budgets, with a maximum excess error of 2.55\%. These results support midpoint decomposition as a simple and effective way to organize subgoals across temporal scales.

\paragraph{Why balance the intervals?}
Balanced placement minimizes exposure to distant targets, whose evidence about the current action can deteriorate through subsequent dynamics. We formalize this through Blackwell's comparison of information: a signal obtained by stochastic processing of another cannot improve optimal decision risk~\cite{rauh2017blackwell}.

Consider a full-state behavioral process with two properties: past actions affect future states only through the current state (\emph{Markov sufficiency}), and the Bayes action-prediction risk depends on target horizon but not trajectory stage (\emph{risk homogeneity}). Both hold, for example, in linear dynamics driven by independent Gaussian action innovations. Let $\mu_{t,r}=\mathbb E[a_t\mid X_t,X_{t+r}]$ and $e^*(r)=\mathbb E\|a_t-\mu_{t,r}\|^2$. Markov sufficiency gives the exact loss of action predictability when the target moves one step farther:
\begin{equation}
 d_r:=e^*(r+1)-e^*(r)
 =\mathbb E\|\mu_{t,r}-\mu_{t,r+1}\|^2\geq0.
 \label{eq:horizon-bayes-gap}
\end{equation}

For a predetermined partition $P$ of $H$ actions, let $R_P$ be the horizon to the next real target at a uniformly sampled action time. At a fixed number of segments, the balanced partition $U$ minimizes every tail probability $\Pr(R_P>r)$. Consequently, its average Bayes risk satisfies
\begin{align}
 J^*(P)-J^*(U)&=\sum_{r=1}^{H-1}w_r(P,U)d_r\geq0,\label{eq:balanced-excess-risk}\\
 w_r(P,U)&:=\Pr(R_P>r)-\Pr(R_U>r)\geq0.\nonumber
\end{align}
\textit{The cost of imbalance is exactly additional long-horizon exposure weighted by lost action predictability.} Midpoint splitting realizes a balanced two-segment partition, and complete bisection levels retain this optimality at finer resolutions.

\section{Conclusion}
\label{sec:conclusion}
We introduced \method{}, a method that jointly learns visual representations and control through explicit multiscale goal decomposition. Recursive midpoint prediction and action supervision train intermediate representations to capture observed states and support prediction of the behavior connecting them. Across four navigation and manipulation environments, Mid-JEPA's frozen representations achieve the highest mean success rates in three environments under a common goal-conditioned controller training protocol. With the jointly trained action head held fixed, recursive subgoal planning improves success over direct goal execution across all four environments, without additional training. Our results support goal decomposition as a learning objective for visual control representations and a mechanism for organizing goal-directed behavior.

\paragraph{Limitation.}
Our method predicts a single latent midpoint using squared-error supervision. When multiple routes connect the same endpoints, this objective may favor averaging across distinct intermediate-state representations, analogous to mode averaging in behavioral cloning. Such averaged predictions may not correspond to reachable intermediate states, limiting the method's ability to handle multimodal trajectories.

\clearpage
\setcounter{dbltopnumber}{2}
\setcounter{dblbotnumber}{2}
{\small\bibliographystyle{ieeenat_fullname}\bibliography{references}}

\clearpage
\maketitlesupplementary
\appendix
\raggedbottom
\makeatletter
\setlength{\@dblfptop}{0pt}
\setlength{\@dblfpsep}{12pt}
\makeatother
\setcounter{table}{0}
\setcounter{figure}{0}
\setcounter{algorithm}{0}
\renewcommand{\thetable}{S\arabic{table}}
\renewcommand{\thefigure}{S\arabic{figure}}
\renewcommand{\thealgorithm}{S\arabic{algorithm}}
\renewcommand{\theHtable}{supp.\arabic{table}}
\renewcommand{\theHfigure}{supp.\arabic{figure}}
\providecommand{\theHalgorithm}{}
\renewcommand{\theHalgorithm}{supp.\arabic{algorithm}}
\section{Implementation Details}
\subsection{Model Architecture \& Training}
\label{impl:training}
\paragraph{Architecture.}
The scratch ViT~\cite{dosovitskiy2021vit} has width 192, 12 blocks, three attention heads, and FFN width 768. Encoder $f$ includes the BN projector (hidden width 2,048); its 192D output feeds all prediction heads and common GC. The midpoint residual MLP has two width-512 hidden layers; $A/S$ each have three. All use LayerNorm and GELU.

\paragraph{Training.}
PointMaze/Ant/Cube sample uniformly among valid length bins $[8,15],[16,31],\ldots,[512,1023]$, then a valid length and start; LIBERO uses spans 16/32/64. Algorithm~\ref{alg:train} specifies recursion and gradients.
Each loss averages output coordinates, then nodes within each depth, valid depths, and windows. Real/predicted branch losses are summed before node averaging.

Table~\ref{impl:train} gives the fixed training budgets. We use seeds 4072--4074, BF16, synchronized BN, and gradient clipping at one.

\begin{table}[ht]
\centering\small
\caption{Internal representation-training settings. P/A/C: PointMaze, Ant, Cube.}
\label{impl:train}
\setlength{\tabcolsep}{3pt}
\begin{tabular}{@{}lll@{}}
\toprule
Setting & P/A/C & LIBERO \\
\midrule
Optimizer & AdamW & AdamW \\
Updates / global batch & 50k / 352 & 5k / 128 \\
Learning rate & $5\times10^{-5}$ & $5\times10^{-5}$ \\
Weight decay & $10^{-3}$ & $10^{-3}$ \\
Warmup updates & 1,000 & 200 \\
Decay & Cosine to $10^{-6}$ & Cosine to $10^{-6}$ \\
Patch size & 4 / 4 / 14 & 8 \\
BN calibration & 2,048 windows & 8,192 anchors \\
\bottomrule
\end{tabular}
\end{table}
\begin{algorithm}[t]
\caption{Complete-tree midpoint and action training}
\label{alg:train}
\small
\begin{algorithmic}[1]
\Require Offline image--action trajectories; $f,M,A,S$
\State Sample $[i,j]$; encode $z_{i:j}\gets f(o_{i:j})$
\State Standardize actions $\bar a_{i:j-1}$ using training statistics
\State Initialize per-level loss accumulators
\State \Call{Visit}{$i,j,z_i,z_j,0$}
\State Sum branch losses per node; average nodes per level
\State Average each loss over its valid levels and windows
\State Add $0.09\,\mathcal L_{\mathrm{SIGReg}}$ on real embeddings
\State Backpropagate and update $f,M,A,S$
\Function{Visit}{$l,r,u,v,\ell$}
  \State $\mathcal E\gets[(z_l,z_r)]$
  \If{$\ell>0$} \State $\mathcal E\gets\mathcal E\mathbin{\Vert}[(u,v)]$ \EndIf
  \For{endpoint pair $e$ in $\mathcal E$}
    \State Accumulate $\mse(A(e),\bar a_l)$ at level $\ell$
    \If{$\ell>0$}
      \State $a_{\mathrm{sum}}\gets\sum_{t=l}^{r-1}\bar a_t$; $L\gets r-l$
      \State Accumulate $\mse(S(e)/L,a_{\mathrm{sum}}/L)$ at level $\ell$
    \EndIf
  \EndFor
  \If{$r-l=1$} \State \Return \EndIf
  \State $m\gets l+\lfloor(r-l)/2\rfloor$; $w\gets M(u,v)$
  \State Accumulate $\mse(w,\sg(z_m))$ at level $\ell$
  \State \Call{Visit}{$l,m,u,w,\ell+1$}
  \State \Call{Visit}{$m,r,w,v,\ell+1$}
  \Comment{do not detach $w$}
\EndFunction
\end{algorithmic}
\end{algorithm}

\paragraph{Baselines and ablations.}
\textbf{Direct} learns to predict the first action of each interval from its observed endpoints. \textbf{Sequential} predicts every internal frame in order without teacher forcing or detaching generated history, supervising internal latents and adjacent actions. Internal methods share data, roots, common-module initialization, and update budgets; supervision differs. \textbf{Direct+$S$} adds real-endpoint sum supervision; \textbf{Mid-JEPA$-S$} removes only the sum loss. Both are trained from scratch under Table~\ref{impl:train}.

DINOv2-S/14~\cite{oquab2023dinov2} supplies frozen public 384D CLS features. LeWM~\cite{maes2026lewm} supplies 192D visual features. On navigation tasks, LeWM uses batch 128, AdamW at $5\times10^{-5}$, weight decay $10^{-3}$, one-epoch warmup, and cosine decay. On LIBERO, LeWM shares the visual initialization and training settings in Table~\ref{impl:train}.

\paragraph{Common GC heads.}
Frozen features receive a fresh three-hidden-layer, width-512 GC head with LayerNorm, GELU, and dropout 0.1. We sample half of the future goals uniformly within the next 50 available actions, and the other half uniformly over the remaining episode up to a maximum interval of $H_{\max}$ actions. During training, $h$ is the number of actions between the current and goal frames. A 64D sinusoidal encoding of $h/H_{\max}$ feeds a $64\!\to\!512\!\to\!512$ GELU MLP; zero-initialized linear maps produce scale $\gamma$ and shift $\beta$, transforming the last hidden feature $x$ to $(1+\gamma)\odot x+\beta$ before the action output.

GC heads use raw-action MSE, batch 1,024, AdamW at $10^{-3}$ with weight decay $10^{-4}$, and 50 epochs of cosine decay to $10^{-5}$. All comparisons use epoch 50; public encoders remain fixed across downstream seeds.

\subsection{Data \& Preprocessing}
\label{impl:data-section}
\paragraph{Sources.}
For PointMaze and Ant, we use oracle navigation policies with action noise in OGBench~\cite{park2025ogbench} to collect successful trajectory segments, each with a fixed goal. Cube retains LeWM's expert-data split. LIBERO-Goal~\cite{liu2023libero} uses 45/5 train/validation demonstrations per task.

\begin{table}[ht]
\centering\small
\caption{Data splits and inputs. Navigation counts are segments; manipulation counts are episodes. $d_a$ is action dimension.}
\label{impl:data}
\setlength{\tabcolsep}{3pt}
\begin{tabular}{@{}lrrcr@{}}
\toprule
Environment & Train & Val. & RGB size & $d_a$ \\
\midrule
PointMaze & 8,635 & 860 & $64\times64$ & 2 \\
Ant & 4,677 & 444 & $64\times64$ & 8 \\
Cube & 9,800 & 200 & $224\times224$ & 5 \\
LIBERO-Goal & 450 & 50 & $128\times256$ & 7 \\
\bottomrule
\end{tabular}
\end{table}

\paragraph{Processing.}
Images use ImageNet normalization. LIBERO horizontally concatenates agent and wrist views in OpenGL orientation; one ViT processes the rectangle with interpolated positional embeddings. Windows stay within episodes. For LIBERO, we pair converted image $t$ with original action $t+1$ and discard the final placeholder action.

\paragraph{LIBERO goals.}
For each task, we render five goal images from successful states in five training demonstrations using both cameras. All methods and seeds use the same goal--initial-state pairs.

\subsection{Evaluation}
\label{impl:eval}
\paragraph{Deployment.}
For each target in the main paper's $\plan(k)$, the controller encodes the latest observation, then predicts and executes one action. The targets remain fixed until the next plan. Repeated $\PLAN(6)$ cycles through depths $6,5,\ldots,0$. All rules share the model within a seed and de-standardize native $A$ outputs. Common GC targets the final goal with $h_t=\min(B-t,50)$, where $B$ is the budget and $t$ the elapsed policy actions; it uses the training horizon normalizer.

\paragraph{Protocol and statistics.}
The main paper's fixed cases, paired goals, and 1,000-action budget are shared across methods. Episodes stop at native success or the budget. Navigation success thresholds are 1.0/0.5 world units for PointMaze/Ant. Success rates use all assigned cases as the denominator. We report mean and sample SD over three training/downstream seeds, weighting tasks equally within each seed.

\section{Additional Results}
\label{supp:additional-results}
Tables~\ref{supp:readout-pointmaze}--\ref{supp:readout-libero} report complete linear and MLP readouts for all 35 targets across four environments. Values are test RMSE ($\downarrow$), reported as mean $\pm$ sample SD over three seeds. Bold marks the lowest mean in each column within each panel. Units and effective test counts are given below each table.

\begin{table*}[!tbp]
\centering\footnotesize
\caption{\textbf{PointMaze complete readouts.} Test RMSE ($\downarrow$), mean $\pm$ sample SD over three seeds.}
\label{supp:readout-pointmaze}
\setlength{\tabcolsep}{1.5pt}
\renewcommand{\arraystretch}{1.08}
\begin{tabular*}{\linewidth}{@{\extracolsep{\fill}}lrrrrr@{}}
\toprule
 & \multicolumn{5}{c}{PointMaze}\\
\cmidrule(lr){2-6}
Method & Pos. & $\Delta$Pos. & \shortstack{First\\action} & \shortstack{Mean\\action} & Span \\
\midrule
\multicolumn{6}{l}{\textit{(a) Linear}}\\[2pt]
Direct & $1.400{\scriptstyle\,\pm\,0.009}$ & $1.439{\scriptstyle\,\pm\,0.023}$ & $0.860{\scriptstyle\,\pm\,0.001}$ & $0.691{\scriptstyle\,\pm\,0.000}$ & $1.091{\scriptstyle\,\pm\,0.001}$ \\
Sequential & $0.691{\scriptstyle\,\pm\,0.020}$ & $0.768{\scriptstyle\,\pm\,0.030}$ & $0.843{\scriptstyle\,\pm\,0.002}$ & $0.668{\scriptstyle\,\pm\,0.001}$ & $1.080{\scriptstyle\,\pm\,0.001}$ \\
LeWM & $0.524{\scriptstyle\,\pm\,0.019}$ & $0.543{\scriptstyle\,\pm\,0.012}$ & $\mathbf{0.825}{\scriptstyle\,\pm\,0.001}$ & $\mathbf{0.643}{\scriptstyle\,\pm\,0.001}$ & $\mathbf{1.076}{\scriptstyle\,\pm\,0.001}$ \\
DINOv2 & $0.686{\scriptstyle\,\pm\,0.000}$ & $0.885{\scriptstyle\,\pm\,0.000}$ & $0.861{\scriptstyle\,\pm\,0.000}$ & $0.686{\scriptstyle\,\pm\,0.000}$ & $1.092{\scriptstyle\,\pm\,0.000}$ \\
\textbf{Mid-JEPA} (ours) & $\mathbf{0.441}{\scriptstyle\,\pm\,0.022}$ & $\mathbf{0.525}{\scriptstyle\,\pm\,0.018}$ & $0.841{\scriptstyle\,\pm\,0.001}$ & $0.666{\scriptstyle\,\pm\,0.001}$ & $1.083{\scriptstyle\,\pm\,0.001}$ \\
\midrule
\multicolumn{6}{l}{\textit{(b) MLP}}\\[2pt]
Direct & $0.328{\scriptstyle\,\pm\,0.011}$ & $0.638{\scriptstyle\,\pm\,0.008}$ & $0.589{\scriptstyle\,\pm\,0.003}$ & $0.322{\scriptstyle\,\pm\,0.002}$ & $0.364{\scriptstyle\,\pm\,0.002}$ \\
Sequential & $0.151{\scriptstyle\,\pm\,0.004}$ & $0.294{\scriptstyle\,\pm\,0.007}$ & $0.536{\scriptstyle\,\pm\,0.002}$ & $0.235{\scriptstyle\,\pm\,0.001}$ & $0.297{\scriptstyle\,\pm\,0.003}$ \\
LeWM & $\mathbf{0.056}{\scriptstyle\,\pm\,0.003}$ & $\mathbf{0.145}{\scriptstyle\,\pm\,0.003}$ & $0.542{\scriptstyle\,\pm\,0.001}$ & $0.242{\scriptstyle\,\pm\,0.001}$ & $\mathbf{0.283}{\scriptstyle\,\pm\,0.001}$ \\
DINOv2 & $0.178{\scriptstyle\,\pm\,0.002}$ & $0.295{\scriptstyle\,\pm\,0.003}$ & $0.611{\scriptstyle\,\pm\,0.001}$ & $0.371{\scriptstyle\,\pm\,0.001}$ & $0.350{\scriptstyle\,\pm\,0.003}$ \\
\textbf{Mid-JEPA} (ours) & $0.153{\scriptstyle\,\pm\,0.004}$ & $0.250{\scriptstyle\,\pm\,0.003}$ & $\mathbf{0.529}{\scriptstyle\,\pm\,0.001}$ & $\mathbf{0.223}{\scriptstyle\,\pm\,0.002}$ & $0.303{\scriptstyle\,\pm\,0.004}$ \\
\bottomrule
\end{tabular*}
\par\vspace{3pt}\raggedright Pos. and displacement use native navigation units; actions retain native units. Span predicts $\log(1+h)$, where $h$ is the recorded interval in steps. All targets use $N=8{,}192$ test samples per seed.
\end{table*}
\begin{table*}[!tbp]
\centering\footnotesize
\caption{\textbf{Ant complete readouts.} Test RMSE ($\downarrow$), mean $\pm$ sample SD over three seeds.}
\label{supp:readout-ant}
\setlength{\tabcolsep}{1.5pt}
\renewcommand{\arraystretch}{1.08}
\begin{tabular*}{\linewidth}{@{\extracolsep{\fill}}lrrrrrrrr@{}}
\toprule
 & \multicolumn{8}{c}{Ant}\\
\cmidrule(lr){2-9}
Method & Pos. & Height & Heading & Joints & $\Delta$Pos. & \shortstack{First\\action} & \shortstack{Mean\\action} & Span \\
\midrule
\multicolumn{9}{l}{\textit{(a) Linear}}\\[2pt]
Direct & $2.877{\scriptstyle\,\pm\,0.113}$ & $0.049{\scriptstyle\,\pm\,0.001}$ & $0.261{\scriptstyle\,\pm\,0.007}$ & $0.510{\scriptstyle\,\pm\,0.014}$ & $2.361{\scriptstyle\,\pm\,0.047}$ & $1.453{\scriptstyle\,\pm\,0.015}$ & $0.932{\scriptstyle\,\pm\,0.008}$ & $1.268{\scriptstyle\,\pm\,0.001}$ \\
Sequential & $0.874{\scriptstyle\,\pm\,0.037}$ & $0.047{\scriptstyle\,\pm\,0.001}$ & $0.151{\scriptstyle\,\pm\,0.007}$ & $0.445{\scriptstyle\,\pm\,0.012}$ & $0.962{\scriptstyle\,\pm\,0.032}$ & $1.442{\scriptstyle\,\pm\,0.012}$ & $0.906{\scriptstyle\,\pm\,0.004}$ & $1.240{\scriptstyle\,\pm\,0.003}$ \\
LeWM & $\mathbf{0.605}{\scriptstyle\,\pm\,0.027}$ & $0.075{\scriptstyle\,\pm\,0.000}$ & $0.301{\scriptstyle\,\pm\,0.123}$ & $0.825{\scriptstyle\,\pm\,0.099}$ & $\mathbf{0.671}{\scriptstyle\,\pm\,0.068}$ & $1.804{\scriptstyle\,\pm\,0.066}$ & $1.070{\scriptstyle\,\pm\,0.052}$ & $\mathbf{1.204}{\scriptstyle\,\pm\,0.043}$ \\
DINOv2 & $1.781{\scriptstyle\,\pm\,0.000}$ & $0.048{\scriptstyle\,\pm\,0.000}$ & $0.291{\scriptstyle\,\pm\,0.000}$ & $0.624{\scriptstyle\,\pm\,0.000}$ & $1.807{\scriptstyle\,\pm\,0.000}$ & $1.663{\scriptstyle\,\pm\,0.000}$ & $1.009{\scriptstyle\,\pm\,0.000}$ & $1.262{\scriptstyle\,\pm\,0.000}$ \\
\textbf{Mid-JEPA} (ours) & $0.794{\scriptstyle\,\pm\,0.043}$ & $\mathbf{0.041}{\scriptstyle\,\pm\,0.003}$ & $\mathbf{0.148}{\scriptstyle\,\pm\,0.003}$ & $\mathbf{0.388}{\scriptstyle\,\pm\,0.004}$ & $0.922{\scriptstyle\,\pm\,0.049}$ & $\mathbf{1.399}{\scriptstyle\,\pm\,0.003}$ & $\mathbf{0.884}{\scriptstyle\,\pm\,0.002}$ & $1.244{\scriptstyle\,\pm\,0.004}$ \\
\midrule
\multicolumn{9}{l}{\textit{(b) MLP}}\\[2pt]
Direct & $1.690{\scriptstyle\,\pm\,0.093}$ & $0.039{\scriptstyle\,\pm\,0.000}$ & $0.125{\scriptstyle\,\pm\,0.002}$ & $0.327{\scriptstyle\,\pm\,0.013}$ & $1.456{\scriptstyle\,\pm\,0.073}$ & $1.264{\scriptstyle\,\pm\,0.015}$ & $0.783{\scriptstyle\,\pm\,0.008}$ & $0.759{\scriptstyle\,\pm\,0.019}$ \\
Sequential & $0.594{\scriptstyle\,\pm\,0.008}$ & $0.033{\scriptstyle\,\pm\,0.001}$ & $\mathbf{0.081}{\scriptstyle\,\pm\,0.003}$ & $0.292{\scriptstyle\,\pm\,0.010}$ & $0.367{\scriptstyle\,\pm\,0.004}$ & $1.212{\scriptstyle\,\pm\,0.014}$ & $0.674{\scriptstyle\,\pm\,0.008}$ & $0.515{\scriptstyle\,\pm\,0.005}$ \\
LeWM & $\mathbf{0.409}{\scriptstyle\,\pm\,0.039}$ & $0.072{\scriptstyle\,\pm\,0.001}$ & $0.218{\scriptstyle\,\pm\,0.147}$ & $0.709{\scriptstyle\,\pm\,0.150}$ & $\mathbf{0.288}{\scriptstyle\,\pm\,0.038}$ & $1.707{\scriptstyle\,\pm\,0.105}$ & $0.964{\scriptstyle\,\pm\,0.098}$ & $0.582{\scriptstyle\,\pm\,0.041}$ \\
DINOv2 & $1.185{\scriptstyle\,\pm\,0.017}$ & $0.038{\scriptstyle\,\pm\,0.000}$ & $0.172{\scriptstyle\,\pm\,0.002}$ & $0.391{\scriptstyle\,\pm\,0.000}$ & $0.914{\scriptstyle\,\pm\,0.001}$ & $1.465{\scriptstyle\,\pm\,0.002}$ & $0.841{\scriptstyle\,\pm\,0.001}$ & $0.692{\scriptstyle\,\pm\,0.008}$ \\
\textbf{Mid-JEPA} (ours) & $0.647{\scriptstyle\,\pm\,0.015}$ & $\mathbf{0.031}{\scriptstyle\,\pm\,0.001}$ & $0.083{\scriptstyle\,\pm\,0.004}$ & $\mathbf{0.261}{\scriptstyle\,\pm\,0.006}$ & $0.403{\scriptstyle\,\pm\,0.018}$ & $\mathbf{1.157}{\scriptstyle\,\pm\,0.006}$ & $\mathbf{0.650}{\scriptstyle\,\pm\,0.004}$ & $\mathbf{0.513}{\scriptstyle\,\pm\,0.004}$ \\
\bottomrule
\end{tabular*}
\par\vspace{3pt}\raggedright Pos., height, joints, displacement, and actions use native units; heading is sine/cosine of yaw. Span predicts $\log(1+h)$, where $h$ is the recorded interval in steps. All targets use $N=8{,}192$ per seed.
\end{table*}
\begin{table*}[!tbp]
\centering\footnotesize
\caption{\textbf{Cube complete readouts.} Test RMSE ($\downarrow$), mean $\pm$ sample SD over three seeds.}
\label{supp:readout-cube}
\setlength{\tabcolsep}{1.5pt}
\renewcommand{\arraystretch}{1.08}
\begin{tabular*}{\linewidth}{@{\extracolsep{\fill}}lrrrrr@{}}
\toprule
 & \multicolumn{5}{c}{Cube}\\
\cmidrule(lr){2-6}
Method & Pos. & EEF & Rel. & Grip. & Contact \\
\midrule
\multicolumn{6}{l}{\textit{(a) Linear}}\\[2pt]
Direct & $2.830{\scriptstyle\,\pm\,0.082}$ & $2.837{\scriptstyle\,\pm\,0.033}$ & $3.451{\scriptstyle\,\pm\,0.065}$ & $0.061{\scriptstyle\,\pm\,0.002}$ & $0.173{\scriptstyle\,\pm\,0.003}$ \\
Sequential & $1.798{\scriptstyle\,\pm\,0.024}$ & $1.483{\scriptstyle\,\pm\,0.058}$ & $2.087{\scriptstyle\,\pm\,0.017}$ & $0.046{\scriptstyle\,\pm\,0.000}$ & $0.150{\scriptstyle\,\pm\,0.003}$ \\
LeWM & $\mathbf{1.435}{\scriptstyle\,\pm\,0.000}$ & $3.718{\scriptstyle\,\pm\,0.000}$ & $3.824{\scriptstyle\,\pm\,0.000}$ & $0.058{\scriptstyle\,\pm\,0.000}$ & $0.177{\scriptstyle\,\pm\,0.000}$ \\
DINOv2 & $5.625{\scriptstyle\,\pm\,0.000}$ & $3.068{\scriptstyle\,\pm\,0.000}$ & $5.167{\scriptstyle\,\pm\,0.000}$ & $0.134{\scriptstyle\,\pm\,0.000}$ & $0.286{\scriptstyle\,\pm\,0.000}$ \\
\textbf{Mid-JEPA} (ours) & $1.466{\scriptstyle\,\pm\,0.054}$ & $\mathbf{0.999}{\scriptstyle\,\pm\,0.037}$ & $\mathbf{1.640}{\scriptstyle\,\pm\,0.019}$ & $\mathbf{0.035}{\scriptstyle\,\pm\,0.000}$ & $\mathbf{0.127}{\scriptstyle\,\pm\,0.002}$ \\
\midrule
\multicolumn{6}{l}{\textit{(b) MLP}}\\[2pt]
Direct & $1.163{\scriptstyle\,\pm\,0.026}$ & $0.996{\scriptstyle\,\pm\,0.014}$ & $0.930{\scriptstyle\,\pm\,0.025}$ & $0.034{\scriptstyle\,\pm\,0.001}$ & $0.116{\scriptstyle\,\pm\,0.001}$ \\
Sequential & $0.779{\scriptstyle\,\pm\,0.011}$ & $0.682{\scriptstyle\,\pm\,0.017}$ & $0.717{\scriptstyle\,\pm\,0.011}$ & $0.030{\scriptstyle\,\pm\,0.000}$ & $0.110{\scriptstyle\,\pm\,0.002}$ \\
LeWM & $\mathbf{0.669}{\scriptstyle\,\pm\,0.001}$ & $1.065{\scriptstyle\,\pm\,0.007}$ & $0.998{\scriptstyle\,\pm\,0.001}$ & $0.031{\scriptstyle\,\pm\,0.001}$ & $0.127{\scriptstyle\,\pm\,0.001}$ \\
DINOv2 & $2.942{\scriptstyle\,\pm\,0.025}$ & $1.672{\scriptstyle\,\pm\,0.012}$ & $2.672{\scriptstyle\,\pm\,0.027}$ & $0.079{\scriptstyle\,\pm\,0.002}$ & $0.194{\scriptstyle\,\pm\,0.003}$ \\
\textbf{Mid-JEPA} (ours) & $0.723{\scriptstyle\,\pm\,0.015}$ & $\mathbf{0.582}{\scriptstyle\,\pm\,0.019}$ & $\mathbf{0.624}{\scriptstyle\,\pm\,0.006}$ & $\mathbf{0.029}{\scriptstyle\,\pm\,0.001}$ & $\mathbf{0.102}{\scriptstyle\,\pm\,0.001}$ \\
\bottomrule
\end{tabular*}
\par\vspace{6pt}
\begin{tabular*}{\linewidth}{@{\extracolsep{\fill}}lrrrrr@{}}
\toprule
 & \multicolumn{5}{c}{Cube}\\
\cmidrule(lr){2-6}
Method & $\Delta$Pos. & $\Delta$EEF & \shortstack{First\\action} & \shortstack{Mean\\action} & Span \\
\midrule
\multicolumn{6}{l}{\textit{(a) Linear}}\\[2pt]
Direct & $3.170{\scriptstyle\,\pm\,0.093}$ & $2.865{\scriptstyle\,\pm\,0.026}$ & $0.644{\scriptstyle\,\pm\,0.002}$ & $0.490{\scriptstyle\,\pm\,0.001}$ & $1.239{\scriptstyle\,\pm\,0.002}$ \\
Sequential & $1.920{\scriptstyle\,\pm\,0.004}$ & $1.605{\scriptstyle\,\pm\,0.046}$ & $0.636{\scriptstyle\,\pm\,0.001}$ & $0.484{\scriptstyle\,\pm\,0.001}$ & $1.232{\scriptstyle\,\pm\,0.001}$ \\
LeWM & $\mathbf{1.237}{\scriptstyle\,\pm\,0.000}$ & $3.635{\scriptstyle\,\pm\,0.000}$ & $0.871{\scriptstyle\,\pm\,0.000}$ & $0.612{\scriptstyle\,\pm\,0.000}$ & $1.246{\scriptstyle\,\pm\,0.000}$ \\
DINOv2 & $5.696{\scriptstyle\,\pm\,0.000}$ & $3.684{\scriptstyle\,\pm\,0.000}$ & $0.806{\scriptstyle\,\pm\,0.000}$ & $0.577{\scriptstyle\,\pm\,0.000}$ & $1.243{\scriptstyle\,\pm\,0.000}$ \\
\textbf{Mid-JEPA} (ours) & $1.598{\scriptstyle\,\pm\,0.060}$ & $\mathbf{1.104}{\scriptstyle\,\pm\,0.036}$ & $\mathbf{0.622}{\scriptstyle\,\pm\,0.002}$ & $\mathbf{0.474}{\scriptstyle\,\pm\,0.001}$ & $\mathbf{1.226}{\scriptstyle\,\pm\,0.002}$ \\
\midrule
\multicolumn{6}{l}{\textit{(b) MLP}}\\[2pt]
Direct & $1.574{\scriptstyle\,\pm\,0.033}$ & $1.342{\scriptstyle\,\pm\,0.020}$ & $0.473{\scriptstyle\,\pm\,0.001}$ & $0.304{\scriptstyle\,\pm\,0.002}$ & $0.423{\scriptstyle\,\pm\,0.004}$ \\
Sequential & $1.031{\scriptstyle\,\pm\,0.017}$ & $0.957{\scriptstyle\,\pm\,0.032}$ & $0.442{\scriptstyle\,\pm\,0.002}$ & $0.257{\scriptstyle\,\pm\,0.002}$ & $0.283{\scriptstyle\,\pm\,0.005}$ \\
LeWM & $0.921{\scriptstyle\,\pm\,0.008}$ & $2.386{\scriptstyle\,\pm\,0.023}$ & $0.707{\scriptstyle\,\pm\,0.002}$ & $0.447{\scriptstyle\,\pm\,0.001}$ & $0.592{\scriptstyle\,\pm\,0.003}$ \\
DINOv2 & $3.087{\scriptstyle\,\pm\,0.015}$ & $2.119{\scriptstyle\,\pm\,0.001}$ & $0.701{\scriptstyle\,\pm\,0.001}$ & $0.469{\scriptstyle\,\pm\,0.000}$ & $0.649{\scriptstyle\,\pm\,0.006}$ \\
\textbf{Mid-JEPA} (ours) & $\mathbf{0.875}{\scriptstyle\,\pm\,0.014}$ & $\mathbf{0.736}{\scriptstyle\,\pm\,0.012}$ & $\mathbf{0.420}{\scriptstyle\,\pm\,0.004}$ & $\mathbf{0.236}{\scriptstyle\,\pm\,0.003}$ & $\mathbf{0.254}{\scriptstyle\,\pm\,0.001}$ \\
\bottomrule
\end{tabular*}
\par\vspace{3pt}\raggedright Pos., EEF, and Rel. denote object, end-effector, and relative positions (cm); their changes are in cm. Grip. and the contact proxy are unitless; actions use native units. Span predicts $\log(1+h)$, where $h$ is the recorded interval in steps. All targets use $N=8{,}192$ per seed.
\end{table*}
\begin{table*}[!tbp]
\centering\footnotesize
\caption{\textbf{LIBERO complete readouts.} Test RMSE ($\downarrow$), mean $\pm$ sample SD over three seeds.}
\label{supp:readout-libero}
\setlength{\tabcolsep}{1.5pt}
\renewcommand{\arraystretch}{1.08}
\begin{tabular*}{\linewidth}{@{\extracolsep{\fill}}lrrrrrr@{}}
\toprule
 & \multicolumn{6}{c}{LIBERO}\\
\cmidrule(lr){2-7}
Method & Pos. & Rel. & Drawer & EEF & Grip. & \shortstack{First\\action} \\
\midrule
\multicolumn{7}{l}{\textit{(a) Linear}}\\[2pt]
Direct & $3.920{\scriptstyle\,\pm\,0.099}$ & $3.596{\scriptstyle\,\pm\,0.104}$ & $1.716{\scriptstyle\,\pm\,0.109}$ & $5.784{\scriptstyle\,\pm\,0.068}$ & $1.475{\scriptstyle\,\pm\,0.042}$ & $0.708{\scriptstyle\,\pm\,0.017}$ \\
Sequential & $3.587{\scriptstyle\,\pm\,0.209}$ & $3.177{\scriptstyle\,\pm\,0.222}$ & $1.403{\scriptstyle\,\pm\,0.063}$ & $4.827{\scriptstyle\,\pm\,0.337}$ & $0.959{\scriptstyle\,\pm\,0.065}$ & $0.642{\scriptstyle\,\pm\,0.011}$ \\
LeWM & $6.512{\scriptstyle\,\pm\,0.562}$ & $6.357{\scriptstyle\,\pm\,0.721}$ & $3.869{\scriptstyle\,\pm\,0.608}$ & $7.916{\scriptstyle\,\pm\,1.224}$ & $2.401{\scriptstyle\,\pm\,0.083}$ & $0.969{\scriptstyle\,\pm\,0.033}$ \\
DINOv2 & $3.394{\scriptstyle\,\pm\,0.000}$ & $3.001{\scriptstyle\,\pm\,0.000}$ & $1.373{\scriptstyle\,\pm\,0.000}$ & $4.727{\scriptstyle\,\pm\,0.000}$ & $1.300{\scriptstyle\,\pm\,0.000}$ & $0.730{\scriptstyle\,\pm\,0.000}$ \\
\textbf{Mid-JEPA} (ours) & $\mathbf{3.154}{\scriptstyle\,\pm\,0.076}$ & $\mathbf{2.836}{\scriptstyle\,\pm\,0.069}$ & $\mathbf{1.201}{\scriptstyle\,\pm\,0.092}$ & $\mathbf{3.912}{\scriptstyle\,\pm\,0.126}$ & $\mathbf{0.734}{\scriptstyle\,\pm\,0.068}$ & $\mathbf{0.587}{\scriptstyle\,\pm\,0.002}$ \\
\midrule
\multicolumn{7}{l}{\textit{(b) MLP}}\\[2pt]
Direct & $2.724{\scriptstyle\,\pm\,0.095}$ & $2.633{\scriptstyle\,\pm\,0.102}$ & $1.014{\scriptstyle\,\pm\,0.144}$ & $3.326{\scriptstyle\,\pm\,0.092}$ & $0.804{\scriptstyle\,\pm\,0.067}$ & $0.555{\scriptstyle\,\pm\,0.016}$ \\
Sequential & $2.922{\scriptstyle\,\pm\,0.112}$ & $2.751{\scriptstyle\,\pm\,0.074}$ & $1.005{\scriptstyle\,\pm\,0.064}$ & $3.543{\scriptstyle\,\pm\,0.142}$ & $0.738{\scriptstyle\,\pm\,0.046}$ & $0.516{\scriptstyle\,\pm\,0.013}$ \\
LeWM & $6.040{\scriptstyle\,\pm\,0.573}$ & $5.939{\scriptstyle\,\pm\,0.768}$ & $3.819{\scriptstyle\,\pm\,0.734}$ & $7.405{\scriptstyle\,\pm\,1.447}$ & $2.164{\scriptstyle\,\pm\,0.057}$ & $0.910{\scriptstyle\,\pm\,0.038}$ \\
DINOv2 & $\mathbf{2.226}{\scriptstyle\,\pm\,0.019}$ & $\mathbf{1.982}{\scriptstyle\,\pm\,0.014}$ & $\mathbf{0.754}{\scriptstyle\,\pm\,0.034}$ & $\mathbf{2.433}{\scriptstyle\,\pm\,0.024}$ & $0.831{\scriptstyle\,\pm\,0.008}$ & $0.559{\scriptstyle\,\pm\,0.003}$ \\
\textbf{Mid-JEPA} (ours) & $2.434{\scriptstyle\,\pm\,0.087}$ & $2.310{\scriptstyle\,\pm\,0.090}$ & $0.807{\scriptstyle\,\pm\,0.065}$ & $2.723{\scriptstyle\,\pm\,0.065}$ & $\mathbf{0.565}{\scriptstyle\,\pm\,0.037}$ & $\mathbf{0.472}{\scriptstyle\,\pm\,0.004}$ \\
\bottomrule
\end{tabular*}
\par\vspace{6pt}
\begin{tabular*}{\linewidth}{@{\extracolsep{\fill}}lrrrrrr@{}}
\toprule
 & \multicolumn{6}{c}{LIBERO}\\
\cmidrule(lr){2-7}
Method & $\Delta$Pos. & $\Delta$Rel. & $\Delta$Drawer & $\Delta$EEF & $\Delta$Grip. & \shortstack{Mean\\action} \\
\midrule
\multicolumn{7}{l}{\textit{(a) Linear}}\\[2pt]
Direct & $3.417{\scriptstyle\,\pm\,0.062}$ & $3.192{\scriptstyle\,\pm\,0.108}$ & $1.490{\scriptstyle\,\pm\,0.041}$ & $4.657{\scriptstyle\,\pm\,0.084}$ & $1.283{\scriptstyle\,\pm\,0.018}$ & $0.620{\scriptstyle\,\pm\,0.014}$ \\
Sequential & $3.003{\scriptstyle\,\pm\,0.027}$ & $2.672{\scriptstyle\,\pm\,0.058}$ & $1.153{\scriptstyle\,\pm\,0.091}$ & $3.954{\scriptstyle\,\pm\,0.175}$ & $0.908{\scriptstyle\,\pm\,0.062}$ & $0.560{\scriptstyle\,\pm\,0.011}$ \\
LeWM & $4.981{\scriptstyle\,\pm\,0.286}$ & $4.774{\scriptstyle\,\pm\,0.328}$ & $2.720{\scriptstyle\,\pm\,0.122}$ & $5.561{\scriptstyle\,\pm\,0.487}$ & $1.945{\scriptstyle\,\pm\,0.048}$ & $0.864{\scriptstyle\,\pm\,0.038}$ \\
DINOv2 & $3.347{\scriptstyle\,\pm\,0.000}$ & $2.752{\scriptstyle\,\pm\,0.000}$ & $1.379{\scriptstyle\,\pm\,0.000}$ & $4.504{\scriptstyle\,\pm\,0.000}$ & $1.278{\scriptstyle\,\pm\,0.000}$ & $0.633{\scriptstyle\,\pm\,0.000}$ \\
\textbf{Mid-JEPA} (ours) & $\mathbf{2.555}{\scriptstyle\,\pm\,0.014}$ & $\mathbf{2.271}{\scriptstyle\,\pm\,0.018}$ & $\mathbf{0.952}{\scriptstyle\,\pm\,0.086}$ & $\mathbf{2.960}{\scriptstyle\,\pm\,0.036}$ & $\mathbf{0.667}{\scriptstyle\,\pm\,0.069}$ & $\mathbf{0.505}{\scriptstyle\,\pm\,0.003}$ \\
\midrule
\multicolumn{7}{l}{\textit{(b) MLP}}\\[2pt]
Direct & $2.357{\scriptstyle\,\pm\,0.013}$ & $2.400{\scriptstyle\,\pm\,0.022}$ & $0.886{\scriptstyle\,\pm\,0.026}$ & $2.933{\scriptstyle\,\pm\,0.013}$ & $0.848{\scriptstyle\,\pm\,0.028}$ & $0.477{\scriptstyle\,\pm\,0.014}$ \\
Sequential & $2.310{\scriptstyle\,\pm\,0.060}$ & $2.255{\scriptstyle\,\pm\,0.022}$ & $0.806{\scriptstyle\,\pm\,0.066}$ & $2.804{\scriptstyle\,\pm\,0.055}$ & $0.702{\scriptstyle\,\pm\,0.057}$ & $0.437{\scriptstyle\,\pm\,0.011}$ \\
LeWM & $4.476{\scriptstyle\,\pm\,0.322}$ & $4.410{\scriptstyle\,\pm\,0.318}$ & $2.170{\scriptstyle\,\pm\,0.244}$ & $5.119{\scriptstyle\,\pm\,0.494}$ & $1.879{\scriptstyle\,\pm\,0.077}$ & $0.804{\scriptstyle\,\pm\,0.048}$ \\
DINOv2 & $2.176{\scriptstyle\,\pm\,0.005}$ & $1.998{\scriptstyle\,\pm\,0.021}$ & $0.712{\scriptstyle\,\pm\,0.015}$ & $2.495{\scriptstyle\,\pm\,0.024}$ & $0.961{\scriptstyle\,\pm\,0.004}$ & $0.464{\scriptstyle\,\pm\,0.001}$ \\
\textbf{Mid-JEPA} (ours) & $\mathbf{1.909}{\scriptstyle\,\pm\,0.016}$ & $\mathbf{1.858}{\scriptstyle\,\pm\,0.027}$ & $\mathbf{0.560}{\scriptstyle\,\pm\,0.019}$ & $\mathbf{2.133}{\scriptstyle\,\pm\,0.025}$ & $\mathbf{0.518}{\scriptstyle\,\pm\,0.038}$ & $\mathbf{0.392}{\scriptstyle\,\pm\,0.005}$ \\
\bottomrule
\end{tabular*}
\par\vspace{3pt}\raggedright Physical states and changes use cm; actions use native units. Pos., Rel., Drawer, EEF, and Grip. denote object position, relative position, drawer opening, end-effector position, and finger-joint opening. Per-seed counts for states and changes: Pos./Rel. 6,281; Drawer 1,733; EEF/Grip. 6,384. Both action targets use 6,384.
\end{table*}

\begin{figure*}[p]
\section{Qualitative Rollouts}
\label{supp:qualitative-rollouts}
Figure~\ref{supp:qualitative-overview} shows selected successful rollouts using Mid-JEPA representations with the common goal-conditioned controller.

\begingroup
\captionsetup{hypcap=false}
\centering
\par\vspace{8pt}\par
\input{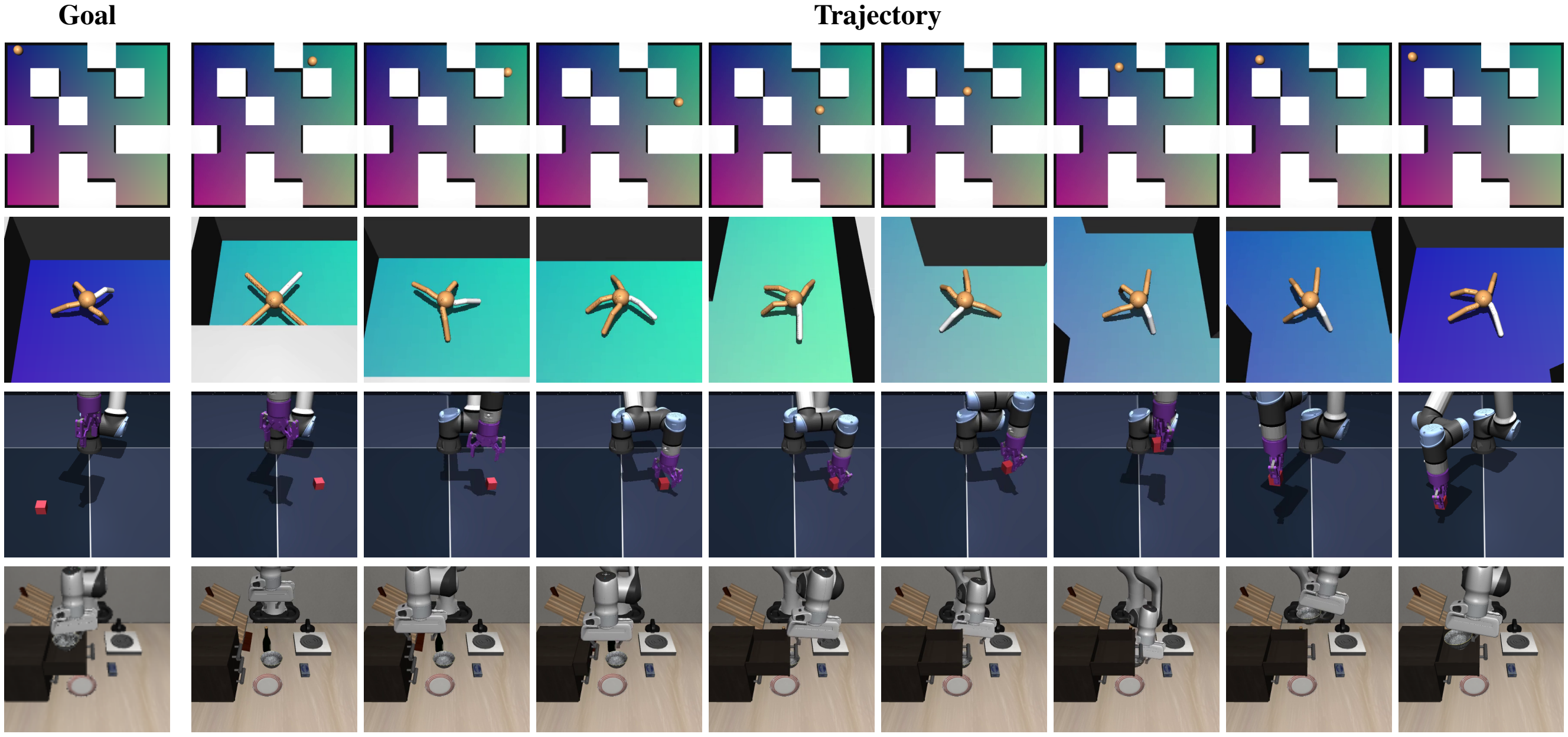}
\caption{\textbf{Qualitative rollouts.} Rows show PointMaze, AntMaze, Cube, and LIBERO from top to bottom. Each row contains the goal followed by eight snapshots ending at first success. Snapshot times are selected separately for each episode.}
\label{supp:qualitative-overview}
\par\endgroup
\end{figure*}

\end{document}